\documentclass[letterpaper]{article}
\usepackage[preprint]{aaai2027}
\usepackage[hyphens]{url}
\usepackage{graphicx}
\usepackage{natbib}
\usepackage{caption}
\usepackage{amsmath,amssymb}
\usepackage{booktabs}
\usepackage{placeins}
\usepackage{array}
\usepackage{multirow}

\title{PROVE: Parsing Cross-View Steps, Relating Correspondence and Correctness, and Order-Aware Verification for Ego-to-Exo Imitation Error Detection}
\author{Xiang Li, Heqian Qiu\corresponding, Zhaofeng Shi, Lanxiao Wang, Linfeng Xu, Hongliang Li\corresponding}
\affiliations{University of Electronic Science and Technology of China\\
xianglee@std.uestc.edu.cn, hqqiu@uestc.edu.cn, zfshi@std.uestc.edu.cn, \{lanxiaowang,lfxu,hlli\}@uestc.edu.cn}

\begin{document}

\maketitle

\begin{abstract}
  Imitation error detection asks whether an egocentric execution correctly reproduces a standard exocentric demonstration. Existing fusion-based methods directly classify ego steps from aligned cross-view features, leaving the supporting reference relation implicit, while a single similarity score cannot distinguish step correspondence from execution correctness. We introduce \textbf{PROVE}, a structured \emph{Parse--Relate--Verify} framework. \emph{Parse} produces localized ego and exo step queries using view-specific encoders, progressive exo-to-ego reference injection, and a shared decoder. \emph{Relate} separately predicts correspondence and correctness for every retained ego--exo pair, allowing an incorrectly executed step to remain associated with its intended reference. \emph{Verify} performs order-aware soft reference assignment with a learnable null option and aggregates pairwise correctness into query-level predictions. This factorization exposes localized steps, reference assignments, pairwise execution quality, and null uncertainty, making the decision process inspectable and modular. On EgoMe under the SAVA-X protocol, PROVE achieves a new \textit{state of the art} with \textbf{21.01} test mean error AUPRC and \textbf{58.34} tIoU, outperforming SAVA-X by \textbf{2.51 AUPRC points} (\textbf{13.6\%} relative) while preserving temporal localization. Results against a controlled cosine baseline further show that reference-conditioned assessment requires structured correspondence and verification rather than semantic similarity alone.

\end{abstract}

\section{Introduction}

Understanding whether a learner can reproduce a standard demonstration is central to procedural intelligence, with applications in skill assessment, instructional feedback, industrial training, and assistive systems. We study Ego$\rightarrow$Exo imitation error detection: an exocentric video records a standard reference demonstration, and an asynchronously captured egocentric video records a learner's subsequent attempt to imitate and re-execute the same procedure. Given this pair, the model must localize steps on the ego timeline and determine whether each was performed correctly with respect to the exo reference.

\noindent\begin{minipage}{\linewidth}
  \centering
  \includegraphics[width=\linewidth]{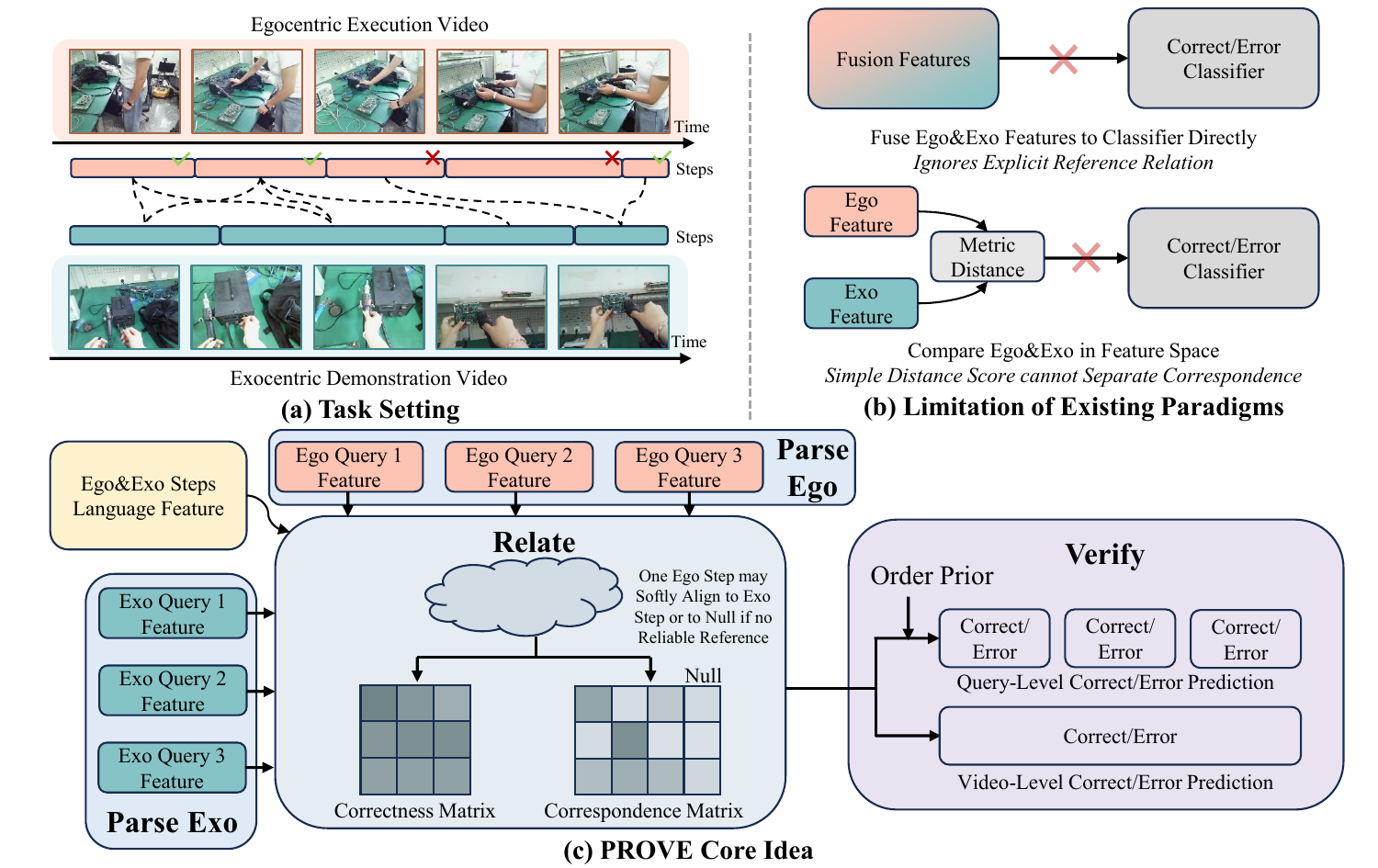}
  \captionof{figure}{Task setting and motivation of PROVE. A representative fusion-based pipeline directly classifies ego steps from cross-view features, while explicit cosine comparison conflates step correspondence with execution correctness. PROVE parses localized steps, models correspondence and correctness separately, and performs order-aware verification with null-reference rejection.}
  \label{fig:motivation}
\end{minipage}

Viewpoint changes suppress shared appearance, the recordings need not align in time, and subtle errors may differ from correct attempts only in object state or motion.

Single-view procedural error detection infers mistakes from the observed execution using task-specific context, expected progress, or procedural logic~\cite{flaborea_prego_2024,shih-polee_error_2024, MIR_2025_03_112}. This is valuable when the task structure is known, but it differs from judging whether a new execution reproduces a particular demonstration.

In reference-conditioned imitation assessment, the standard exo video itself specifies the expected objects, actions, states, and step order. This evidence is richer than a predefined error label or handcrafted task rule, better reflects real training and operation settings, and offers a more extensible route across procedures. EgoMe~\cite{qiu_egome_2025} instantiates this setting with paired demonstrations and executions. SAVA-X~\cite{li2026sava} aligns and fuses their cross-view features before directly classifying ego steps. Although this design uses the reference effectively, the correspondence supporting each correctness decision remains implicit in the fused representation.

A natural alternative is to decouple the views through an explicit metric. We therefore construct a controlled baseline with independent parsing streams, cosine-based query matching under monotonic assignment, and correctness confidence derived directly from the matched similarity. Its test mean AUPRC is only 11.47, compared with 18.50 for SAVA-X, showing that imitation correctness is not a simple cosine-distance decision. Low similarity may result from viewpoint change or a different step, whereas high semantic similarity can hide an incorrect object state or interaction. Reference-conditioned assessment must instead model step correspondence and execution correctness separately, use procedural order as supporting evidence, preserve ambiguity among candidates, and reject unsupported references.

We accordingly formulate Ego$\rightarrow$Exo assessment as three questions. \emph{Parse}: which temporally localized steps occur in each video? \emph{Relate}: which exo step, if any, corresponds to each ego step? \emph{Verify}: conditioned on that correspondence, was the step executed correctly? Parsing must retain view-specific evidence and uncertain boundaries; relating must bridge viewpoint and duration changes; verification must capture fine-grained deviations without confusing them with semantic mismatch. Missing, repeated, or locally reordered steps further rule out a rigid one-to-one alignment.

We introduce \textbf{PROVE}, a Parse--Relate--Verify framework for this factorization. View-specific encoders preserve complementary ego and exo cues, while progressive asymmetric modules inject exocentric context into the ego stream. A shared decoder produces independent step queries for both views, and two relation heads separately predict correspondence and correctness for every cross-view pair. After sorting valid queries by predicted temporal center, normalized rank differences softly assist correspondence formation. Row-wise softmax with a learnable null reference preserves uncertainty over exo candidates, and the final correctness probability aggregates pairwise evidence under this distribution. Thus, an incorrectly executed instance of the intended step can have high correspondence and low correctness, while null is not directly supervised as an error category and instead denotes insufficient reference support.

We evaluate PROVE on EgoMe under the SAVA-X protocol, reporting temporally grounded error AUPRC, localization quality, pseudo-correspondence diagnostics, unseen-procedure generalization, and efficiency. PROVE raises test mean error AUPRC from 18.50 to 21.01, a gain of 2.51 points or 13.6\% relative, while preserving temporal localization (58.34 versus 58.32 tIoU). Controlled analyses isolate asymmetric reference injection, auxiliary supervision, separate correspondence and correctness modeling, null rejection, and the order prior.

Our contributions are threefold:
\begin{itemize}
    \item We factorize Ego$\rightarrow$Exo imitation assessment into step parsing, cross-view correspondence, and reference-conditioned correctness, exposing the evidence behind each decision.
    \item We develop PROVE, which combines view-specific encoding, asymmetric reference injection, shared query decoding, and separate correspondence and correctness relations.
    \item We introduce order-aware null-reference aggregation, where normalized ranks softly bias correspondence toward order-consistent candidates and a distinct null state supports reference rejection.
\end{itemize}

\section{Related Work}

\subsection{Video Events and Procedural Mistake Understanding}

Dense video captioning jointly localizes and describes events, evolving from proposal-based pipelines~\cite{krishna2017dense,xu2019joint} to query-based set prediction and parallel decoding~\cite{wang_endtoend_2021,yang2023vid2seq}. These models provide a useful mechanism for parsing untrimmed procedures into temporally localized semantic units; Exo2EgoDVC further studies procedural captioning across exocentric and egocentric sources~\cite{ohkawa_exo2egodvc_2024}. Progress-aware segmentation likewise exploits procedural evolution to recognize online action boundaries~\cite{yuhanshen_progressaware_2024}. Procedural mistake research instead targets deviations from expected task execution. PREGO performs online mistake detection in egocentric procedures~\cite{flaborea_prego_2024}, while other work develops egocentric error-detection models~\cite{shih-polee_error_2024,mazzamuto_gazing_2025,huang_modeling_2025} and datasets with execution errors, including IndustReal~\cite{schoonbeek_industreal_2024}. These approaches motivate robust step modeling, but typically assess a single stream or implicit task progress. They do not expose which step in a separate cross-view demonstration supports each correctness decision. PROVE couples event parsing with explicit correspondence and correctness relations.

\subsection{Cross-View Video Understanding}

Cross-view video learning connects observations with different visual statistics. Actor--observer modeling jointly represents first- and third-person videos~\cite{sigurdsson_actor_2018}, and ego--exo transfer learns first-person representations from third-person data~\cite{li_egoexo_2021}. Large paired resources such as Ego-Exo4D support skilled-activity understanding across viewpoints~\cite{grauman_egoexo4d_2024}. More recent methods learn view-invariant representations through temporal alignment of unpaired videos~\cite{xue_learning_2023,luo_viewpoint_2025}, exploit synchronized pairs for action segmentation transfer~\cite{quattrocchi_synchronization_2024}, or translate between viewpoints~\cite{cheng_4diff_2024}. EgoMe introduces paired standard demonstrations and subsequent executions for real-world imitation~\cite{qiu_egome_2025}. SAVA-X aligns and fuses the paired views before directly classifying imitation errors~\cite{li2026sava}. PROVE retains this reference--execution asymmetry but makes the supporting step relation explicit by separating correspondence from correctness and permitting null reference rejection.

\section{Problem Formulation}

Given an exocentric reference $V^{\mathrm{exo}}$ and an asynchronously captured egocentric execution $V^{\mathrm{ego}}$, the goal is to localize ego steps and assess each against the reference. We assume neither a shared clock nor a complete one-to-one mapping: an execution may omit, repeat, or reorder demonstrated steps. With a query budget $N_q$, the model predicts
\begin{gather}
\widehat{\mathcal D}^{\mathrm{ego}}
=\{(\widehat{\mathbf b}_i,\widehat p_i^{\mathrm{event}},
\widehat p_i^{\mathrm{correct}})\}_{i=1}^{N_q},
\label{eq:problem_output}
\end{gather}
where $\widehat{\mathbf b}_i=(\widehat c_i,\widehat w_i)$ gives the normalized center and duration, and the two scores give event confidence and reference-conditioned correctness, respectively.

For each retained ego query $i\in\mathcal I^{\mathrm{ego}}$, we decompose correctness over retained exo queries into correspondence and conditional correctness:
\begin{gather}
\widehat p_i^{\mathrm{correct}}
=\sum_{j\in\mathcal I^{\mathrm{exo}}}\alpha_{ij}
\widehat p_{ij}^{\mathrm{correct}},
\label{eq:factorization}
\\
\sum_{j\in\mathcal I^{\mathrm{exo}}}\alpha_{ij}
+\alpha_i^{\varnothing}=1.\notag
\end{gather}
Here $\alpha_{ij}$ is the correspondence mass, $\widehat p_{ij}^{\mathrm{correct}}$ is pairwise conditional correctness, and $\alpha_i^{\varnothing}$ is the null mass for insufficient support. Since non-null weights sum to $1-\alpha_i^{\varnothing}$, high null probability suppresses positive evidence rather than acting as a supervised error category. The benchmark error score is $1-\widehat p_i^{\mathrm{correct}}$.

This formulation separates two common failures. An incorrectly executed known step may retain high correspondence with its intended reference but have low pairwise correctness. In contrast, an extra or unsupported ego step may receive high null mass without being forced onto an unrelated exo step.

% TODO(figure): Keep the original architecture layout. For the final artwork,
% rename PRISM to PROVE and use Correspondence/Correctness while
% retaining the progressive PRIM blocks after the encoder layers.
\begin{figure*}[t]
  \centering
  \includegraphics[width=0.95\textwidth]{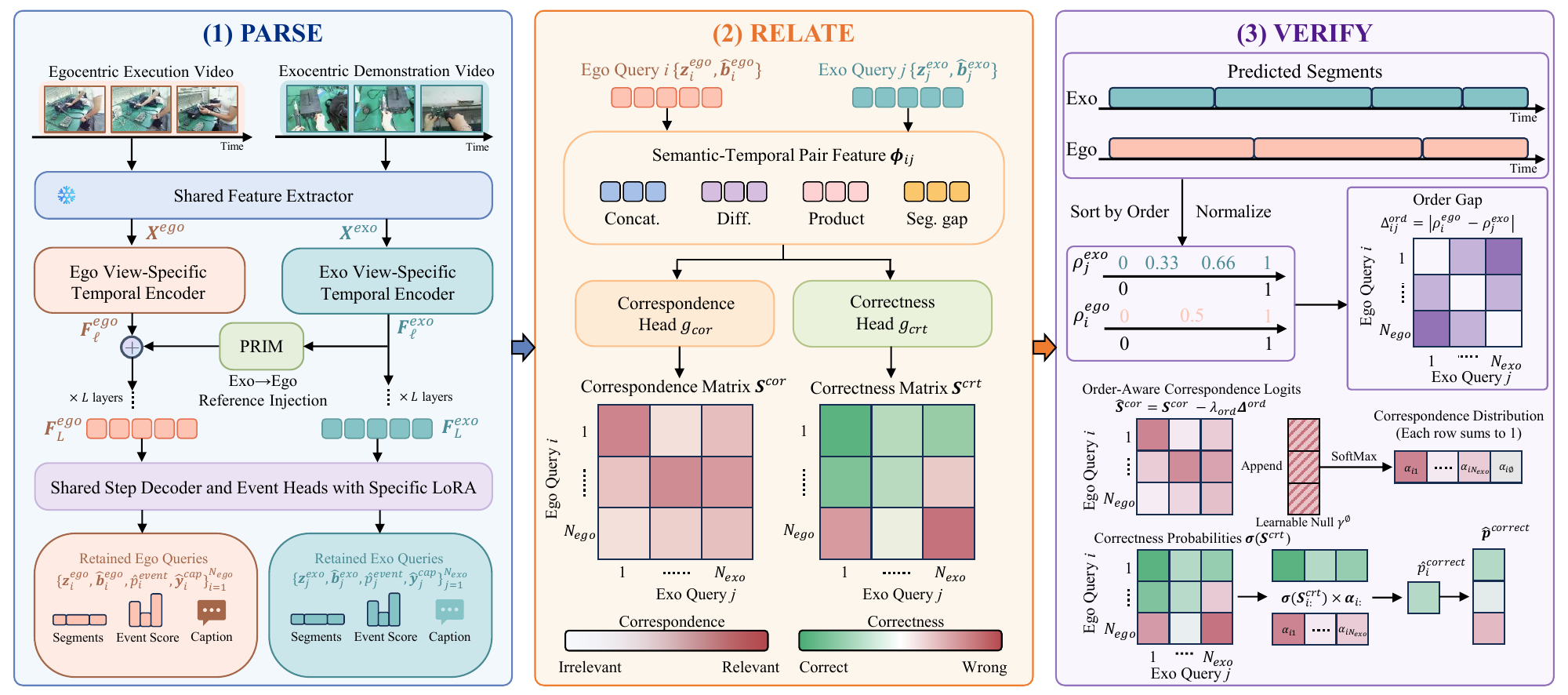}
  \caption{
    \textbf{Architecture of PROVE}. Parse produces localized ego and exo step queries using view-specific encoders, progressive exo-to-ego reference injection, and a shared decoder with view-specific heads. Relate predicts separate correspondence and conditional-correctness matrices from semantic-temporal pair features. Verify applies a normalized order prior, appends a learnable null reference, and aggregates pairwise correctness under the resulting soft distribution.}
  \label{fig:overview}
\end{figure*}

\section{PROVE}
\label{sec:prove}

\subsection{Overview}

PROVE follows the factorization in Eq.~\eqref{eq:factorization}. It first parses both videos into localized step queries, separately estimates whether every ego--exo pair corresponds and whether the ego realization is correct, and then verifies each ego query under an order-aware distribution over candidate references. Figure~\ref{fig:overview} summarizes this Parse--Relate--Verify pipeline. The interfaces between these stages are explicit: parsing returns step queries and temporal segments; relating returns two pairwise matrices; verification converts them into one correctness probability per valid ego query. This separation makes the intermediate decision path inspectable and allows each stage to be evaluated independently.

\subsection{Parsing Cross-View Steps}

Let $\mathbf F_0^u=\mathbf X^u$ denote frozen clip features for view $u\in\{\mathrm{ego},\mathrm{exo}\}$. The two streams use architecturally identical but unshared encoders. After each layer, a Progressive Reference Injection Module (PRIM) retrieves exo context and selectively injects it into the ego stream:
\begin{gather}
\mathbf E_\ell^u=\operatorname{Enc}_\ell^u(\mathbf F_{\ell-1}^u),
\qquad u\in\{\mathrm{ego},\mathrm{exo}\},\notag\\
\mathbf C_\ell=\operatorname{MHA}_\ell(
\mathbf E_\ell^{\mathrm{ego}},\mathbf E_\ell^{\mathrm{exo}},
\mathbf E_\ell^{\mathrm{exo}}),\notag\\
\mathbf F_\ell^{\mathrm{ego}}=\mathbf E_\ell^{\mathrm{ego}}
+\sigma(\beta_\ell)\mathbf G_\ell\odot\mathbf C_\ell,\qquad
\mathbf F_\ell^{\mathrm{exo}}=\mathbf E_\ell^{\mathrm{exo}}.
\label{eq:reference_injection}
\end{gather}
Multi-head attention uses ego queries and exo keys and values. A token-channel MLP computes the sigmoid gate $\mathbf G_\ell\in[0,1]^{T_{\mathrm{ego}}\times d}$ from ego features, exo context, their absolute difference, and element-wise product. Here $T_u$ counts tokens in view $u$, $\beta_\ell$ is learnable, $\sigma$ is sigmoid, and $\odot$ is the element-wise product. We omit normalization, dropout, and feed-forward updates.

The asymmetry is deliberate. Ego features emphasize hand--object interactions and camera motion, whereas exo features retain global body configuration and procedural context; unshared encoders preserve these complementary cues instead of enforcing premature view invariance. The exo stream represents the standard and should remain independent of execution errors. One-way exo-to-ego injection preserves this role and makes the exo representation reusable across executions.

A shared decoder then applies a common step-parsing rule to both streams using view-specific query embeddings:
\begin{gather}
\mathbf H^u=\operatorname{Dec}(\mathbf Q^u,\mathbf F_L^u),
\qquad u\in\{\mathrm{ego},\mathrm{exo}\}.
\label{eq:shared_decoder}
\end{gather}
Here $\mathbf Q^u,\mathbf H^u\in\mathbb R^{N_q\times d}$ are the view-specific query embeddings and decoded states. Each query predicts event confidence, segment, and caption through lightweight view-adapted heads~\cite{hu2022lora}. Sharing the decoder encourages a common step notion, while independent queries avoid index-wise correspondence. Relations are inferred from decoded content and segments. Because the exo encoder and decoder do not depend on ego input, their outputs can be cached across executions.

\subsection{Relating Correspondence and Correctness}

Decoded states are projected and normalized into step representations $\mathbf z_i^{\mathrm{ego}}$ and $\mathbf z_j^{\mathrm{exo}}$. For every retained cross-view pair, PROVE constructs a semantic-temporal feature and predicts two logits:
\begin{gather}
\boldsymbol\phi_{ij}=[\mathbf z_i^{\mathrm{ego}};\mathbf z_j^{\mathrm{exo}};
|\mathbf z_i^{\mathrm{ego}}-\mathbf z_j^{\mathrm{exo}}|;
\mathbf z_i^{\mathrm{ego}}\odot\mathbf z_j^{\mathrm{exo}};
\Delta\mathbf b_{ij}],\notag\\
s_{ij}^{\mathrm{cor}}=g_{\mathrm{cor}}(\boldsymbol\phi_{ij}),\qquad
s_{ij}^{\mathrm{crt}}=g_{\mathrm{crt}}(\boldsymbol\phi_{ij}),\notag\\
\widehat p_{ij}^{\mathrm{correct}}=\sigma(s_{ij}^{\mathrm{crt}}).
\label{eq:pairwise_relations}
\end{gather}
Here $\Delta\mathbf b_{ij}=[|\widehat c_i^{\mathrm{ego}}-\widehat c_j^{\mathrm{exo}}|;|\widehat w_i^{\mathrm{ego}}-\widehat w_j^{\mathrm{exo}}|]$ contains gaps between independently normalized segments. The independent MLPs $g_{\mathrm{cor}}$ and $g_{\mathrm{crt}}$ predict correspondence and pairwise correctness, respectively.

The resulting matrices $\mathbf S^{\mathrm{cor}},\mathbf S^{\mathrm{crt}}\in\mathbb R^{N_{\mathrm{ego}}\times N_{\mathrm{exo}}}$, where $N_u=|\mathcal I^u|$, contain correspondence and pairwise correctness logits. The former provides pairwise reference evidence, whereas the latter evaluates execution quality conditioned on each candidate reference. A corresponding but incorrect pair can score high in the former and low in the latter; only correspondence later receives a null candidate. Separate heads thus avoid conflating step identity with execution quality.

All retained pairs are evaluated before aggregation, preserving alternatives that hard pre-matching would discard. Although correspondence receives no direct pair-level supervision, the query-level correctness loss back-propagates through the soft assignment weights. The correspondence head is therefore optimized to place mass on exo candidates whose conditional correctness predictions explain the ego label.

\subsection{Order-Aware Verification}

The count head predicts $N_u$; the top-$N_u$ queries by event confidence form $\mathcal I^u$ and are sorted by predicted center. Let $r_i^u\in\{0,\ldots,N_u-1\}$ be a retained query's temporal rank. The discrete ranks are stop-gradient indices. Their normalized rank and cross-view gap are
\begin{gather}
\rho_i^u=\frac{r_i^u}{\max(N_u-1,1)},\qquad
\Delta_{ij}^{\mathrm{ord}}=|\rho_i^{\mathrm{ego}}-\rho_j^{\mathrm{exo}}|.
\label{eq:order_gap}
\end{gather}
PROVE combines this duration-invariant order prior with learned correspondence and appends a null candidate:
\begin{gather}
\widetilde s_{ij}^{\mathrm{cor}}
=s_{ij}^{\mathrm{cor}}
-\lambda_{\mathrm{ord}}\Delta_{ij}^{\mathrm{ord}},\notag\\
[\boldsymbol\alpha_{i:},\alpha_i^{\varnothing}]
=\operatorname{softmax}(
[\widetilde{\mathbf s}_{i:}^{\mathrm{cor}},\gamma^{\varnothing}]).
\label{eq:null_correspondence}
\end{gather}
$\lambda_{\mathrm{ord}}$ controls the soft order preference, and $\gamma^{\varnothing}$ is a learnable null logit. Visual evidence can override order, while null rejects unreliable support without denoting a specific error.

The final correctness probability aggregates conditional evidence under the non-null correspondence weights:
\begin{gather}
\widehat p_i^{\mathrm{correct}}
=\sum_{j\in\mathcal I^{\mathrm{exo}}}\alpha_{ij}
\sigma(s_{ij}^{\mathrm{crt}})
=\sum_{j\in\mathcal I^{\mathrm{exo}}}\alpha_{ij}
\widehat p_{ij}^{\mathrm{correct}}.
\label{eq:correctness_aggregation}
\end{gather}
For $\alpha_i^{\varnothing}<1$, the score equals expected correctness conditional on a non-null reference, scaled by the non-null mass $1-\alpha_i^{\varnothing}$.

\begin{table*}[!t]\small
\centering
\setlength{\tabcolsep}{7pt}
\begin{tabular*}{1\textwidth}{@{\extracolsep{\fill}}l*{5}{c}
  @{}@{\hspace{8pt}}!{\vrule width .8pt}@{\hspace{2pt}}@{}
  *{5}{c}}
\toprule
\multirow{2}{*}[-0.8ex]{\textbf{Method}}
& \multicolumn{4}{c}{\textbf{AUPRC on Validation}}
& \multirow{2}{*}[-0.8ex]{\textbf{tIoU}}
& \multicolumn{4}{c}{\textbf{AUPRC on Test}}
& \multirow{2}{*}[-0.8ex]{\textbf{tIoU}} \\
\cmidrule(lr){2-5}\cmidrule(lr){7-10}
& 0.3 & 0.5 & 0.7 & Mean & 
& 0.3 & 0.5 & 0.7 & Mean & \\
\midrule
\multicolumn{11}{@{\extracolsep{\fill}}l}{\emph{Detection and Fusion Models}}\\
PDVC~\cite{wang_endtoend_2021}
& 28.21 & 20.48 & 7.95 & 18.88 & 58.58
& 25.74 & 18.08 & 4.79 & 16.20 & 57.98\\
Exo2EgoDVC~\cite{ohkawa_exo2egodvc_2024}
& 31.33 & 20.27 & 7.49 & 19.69 & 59.06
& 26.26 & 16.30 & 5.42 & 15.99 & 58.15\\
ActionFormer~\cite{zhang_actionformer_2022}
& 31.37 & 15.41 & 2.63 & 16.47 & 48.89
& 26.96 & 12.88 & 2.40 & 14.08 & 48.25\\
TriDet~\cite{shi_tridet_2023}
& 30.04 & 14.61 & 2.44 & 15.70 & 49.05
& 26.27 & 13.16 & 1.89 & 13.77 & 49.02\\
SAVA-X~\cite{li2026sava}
& 33.56 & 24.04 & 9.48 & 22.36 & \textbf{59.31}
& 29.37 & 19.86 & 6.26 & 18.50 & 58.32\\
\midrule
\multicolumn{11}{@{\extracolsep{\fill}}l}{\emph{Reference-Conditioned Verification}}\\
Explicit metric baseline
& 16.10 & 11.28 & 4.65 & 10.68 & 53.65 & 17.76 & 12.29 & 4.36 & 11.47 & 53.68\\
\textbf{PROVE}
& \textbf{36.27} & \textbf{24.14} & \textbf{10.15} & \textbf{23.52}  &59.15 & \textbf{34.18} & \textbf{21.75} & \textbf{7.10} & \textbf{21.01} & \textbf{58.34}\\
\bottomrule
\end{tabular*}
\caption{Imitation-error detection on EgoMe. AUPRC is reported for the error class. External baseline values follow the SAVA-X protocol.}
\label{tab:main_results}
\end{table*}

\subsection{Training Objectives}

PROVE is trained end-to-end with five terms:
\begin{gather}
\mathcal L=\mathcal L_{\mathrm{dvc}}+\lambda_c\mathcal L_{\mathrm{correct}}
+\lambda_r\mathcal L_{\mathrm{rank}}+\lambda_v\mathcal L_{\mathrm{vid}}
+\lambda_t\mathcal L_{\mathrm{txt}}.
\label{eq:overall_loss}
\end{gather}
The coefficients $\lambda_c$, $\lambda_r$, $\lambda_v$, and $\lambda_t$ weight query correctness, error ranking, video-level verification, and text alignment, respectively.
Step parsing uses DVC-style set prediction~\cite{wang_endtoend_2021,zhu_deformable_2021}, with $\mathcal L_{\mathrm{dvc}}=\mathcal L_{\mathrm{dvc}}^{\mathrm{ego}}+\mathcal L_{\mathrm{dvc}}^{\mathrm{exo}}$. Hungarian assignment supervises event confidence, generalized-IoU localization, step count, and captioning in each view. Let $\mathcal R$ be the ego queries assigned to annotated steps, $y_i^{\mathrm{correct}}\in\{0,1\}$ their correctness labels, and $a_i=\operatorname{logit}(\widehat p_i^{\mathrm{correct}})$. Query correctness uses error-weighted binary cross-entropy with logits,
\begin{gather}
\mathcal L_{\mathrm{correct}}
=\frac{1}{|\mathcal R|}\sum_{i\in\mathcal R}
w_i\,\ell_{\mathrm{bce}}(a_i,y_i^{\mathrm{correct}}),\\
w_i=\begin{cases}w_{\mathrm{err}},&y_i^{\mathrm{correct}}=0,\\1,&y_i^{\mathrm{correct}}=1.\end{cases}\notag
\label{eq:correctness_loss}
\end{gather}
$w_{\mathrm{err}}$ upweights annotated error steps relative to correct steps.
We also rank detected errors above hard candidate queries. With error score $e_i=-a_i$, per-video error-query and hard-negative sets $\mathcal E_v$ and $\mathcal H_v$, and margin $m$,
\begin{gather}
\mathcal L_{\mathrm{rank}}=\frac{1}{|\mathcal P|}
\sum_{(i,k)\in\mathcal P}\operatorname{softplus}(m-e_i+e_k),\\
\mathcal P=\bigcup_v\{(i,k)\mid i\in\mathcal E_v,\ k\in\mathcal H_v\}.\notag
\label{eq:ranking_loss}
\end{gather}
For each video $v$, $\mathcal H_v$ is mined without crossing batch items: among the retained candidates, we exclude all Hungarian-matched annotated errors and select the $K_h$ remaining queries with the highest predicted error scores. These can include matched correct steps or unmatched/background queries.
We set $\mathcal L_{\mathrm{rank}}=0$ when $\mathcal P$ is empty.
Because $a_i$ depends on the aggregated probability in Eq.~\eqref{eq:correctness_aggregation}, both relation heads receive gradients from these query-level objectives. Training uses no direct cross-view pair labels, relation-level ranking, structural alignment, or cycle-consistency loss; thus correspondence is learned implicitly.

For video-level verification, retained queries are pooled as $\mathbf v^u=\operatorname{Norm}(\sum_{i\in\mathcal I^u}\omega_i^u\mathbf z_i^u)$, where $\operatorname{Norm}$ is $\ell_2$ normalization and $\boldsymbol\omega^u$ is a softmax over event scores. For batch-video indices $a$ and $b$, the three-layer MLP $g_{\mathrm{vid}}$ produces
\begin{gather}
s_{ab}^{\mathrm{vid}}=g_{\mathrm{vid}}([\mathbf v_a^{\mathrm{ego}};
\mathbf v_b^{\mathrm{exo}};|\mathbf v_a^{\mathrm{ego}}-
\mathbf v_b^{\mathrm{exo}}|;\mathbf v_a^{\mathrm{ego}}\odot
\mathbf v_b^{\mathrm{exo}}]).
\label{eq:video_verification}
\end{gather}
$\mathcal L_{\mathrm{vid}}$ is binary focal loss over valid batch pairs. The target is 1 for a paired correct execution and 0 for a paired video containing an annotated error; off-diagonal pairs are also 0. A frozen text encoder maps step descriptions to embeddings that regularize Hungarian-matched visual steps~\cite{bge_embedding}. For $M_u$ matched steps of view $u$ in a minibatch, $\ell_2$-normalized visual projections $\boldsymbol\nu_k^u$ and frozen text embeddings $\mathbf t_k^u$ give one-way InfoNCE,
\begin{gather}
\mathcal L_{\mathrm{txt}}^{u}=-\frac{1}{M_u}\sum_{k=1}^{M_u}
\log\frac{\exp((\boldsymbol\nu_k^u)^\top\mathbf t_k^u/\tau_t)}
{\sum_{l=1}^{M_u}\exp((\boldsymbol\nu_k^u)^\top\mathbf t_l^u/\tau_t)},\\
\mathcal L_{\mathrm{txt}}=\mathcal L_{\mathrm{txt}}^{\mathrm{ego}}
+\mathcal L_{\mathrm{txt}}^{\mathrm{exo}}.\notag
\label{eq:text_alignment}
\end{gather}
Both modalities are normalized before similarity computation; $\tau_t$ is the text-alignment temperature.

\section{Experiments}
\label{sec:experiments}

\subsection{Experimental Setup}

\paragraph{Dataset and protocol.}
We evaluate on EgoMe~\cite{qiu_egome_2025}, which provides asynchronous exocentric demonstrations and egocentric executions with temporal step annotations and imitation-correctness labels. Following SAVA-X~\cite{li2026sava}, we use RGB input and the official train/validation/test split containing 4,777/997/2,128 video pairs. Given an exo reference, evaluation localizes steps and predicts their correctness on the ego timeline. All internal variants use the same data, training schedule, and checkpoint-selection protocol.

\paragraph{Evaluation.}
Following SAVA-X~\cite{li2026sava}, we report error-class AUPRC at tIoU thresholds $\{0.3,0.5,0.7\}$ and their mean. We also report average tIoU~\cite{fujita2020soda} for temporal localization. Event confidence retains queries, while each retained query is evaluated with error score $1-\widehat p_i^{\mathrm{correct}}$; detection matching follows SAVA-X.

\paragraph{Implementation details.}
We sample frozen TSP features~\cite{alwassel_tsp_2021,caba2015activitynet} at 5 fps and encode annotated ego/exo step descriptions with a frozen 768-dim \texttt{bge-base-zh} encoder~\cite{bge_embedding}. PROVE uses 20 queries, two 512-dim encoder and decoder layers with 2048-dim FFNs, progressive PRIM, and rank-8 view-specific LoRA adapters on the shared parsing heads. We train with AdamW~\cite{loshchilovdecoupled}, batch size 16, learning rate $10^{-4}$, and weight decay $5\!\times\!10^{-4}$. We set $(\lambda_c,\lambda_r,\lambda_v,\lambda_t)=(2,0.25,0.25,0.1)$, $w_{\mathrm{err}}=4$, $m=0.2$, $K_h=8$, $\lambda_{\mathrm{ord}}=0.5$, and $\tau_t=0.07$; $\gamma^{\varnothing}$ is initialized to zero. Other DVC settings follow PDVC~\cite{wang_endtoend_2021}.

\subsection{Main Results}

PROVE improves test mean AUPRC from 18.50 to 21.01 over SAVA-X (\textit{state of the art}), a \textbf{gain of 2.51} points and a 13.6\% relative improvement, while tIoU remains nearly unchanged (58.34 versus 58.32). The improvement therefore comes primarily from reference-conditioned correctness reasoning rather than more permissive temporal localization. The controlled explicit metric baseline reaches only 11.47 mean AUPRC because cosine proximity alone cannot determine both which step is being attempted and whether it is executed correctly. PROVE instead learns separate correspondence and correctness relations and aggregates pairwise evidence under a soft reference distribution. Its largest gain over SAVA-X occurs at tIoU 0.3 (4.81 points), indicating that gains are concentrated among error instances with approximate rather than strict temporal overlap.

\subsection{Ablation Studies}

\paragraph{Parsing and Auxiliary Supervision.}
\begin{table}[!htbp]\small
\centering
\setlength{\tabcolsep}{8pt}
\begin{tabular}{lcccc}
\toprule
\textbf{Variant} & \textbf{0.3} & \textbf{0.5} & \textbf{0.7} & \textbf{Mean}\\
\midrule
PROVE & \textbf{36.27} & \textbf{24.14} & \textbf{10.15} & \textbf{23.52}\\
w/o PRIM & 34.82 & 22.60 & 8.85 & 22.09\\
w/o $\mathcal L_{\mathrm{vid}}$ & 35.34 & 23.26 & 8.51 & 22.37\\
w/o $\mathcal L_{\mathrm{txt}}$ & 36.04 & 23.87 & 9.34 & 23.08\\
w/o $\mathcal L_{\mathrm{rank}}$ & 34.64 & 23.28 & 9.33 & 22.42\\
\bottomrule
\end{tabular}
\caption{Parsing and auxiliary-supervision ablation on validation. Entries are error-class AUPRC.}
\label{tab:component_ablation}
\end{table}
Table~\ref{tab:component_ablation} separates parsing-side reference injection from auxiliary supervision. PRIM provides the largest observed individual gain, indicating that reference cues are most useful when introduced before step decoding. Video-level supervision contributes more overall than text alignment, while the latter has its largest effect at the strict tIoU 0.7 threshold. Removing PRIM or auxiliary objectives produces the lower reported mean AUPRC, showing that the parsing representation and its regularizers are complementary.

\paragraph{Verification Factorization.}
\begin{table}[!htbp]\small
\centering
\setlength{\tabcolsep}{4pt}
\begin{tabular}{lcccc}
\toprule
\textbf{Variant} & \textbf{0.3} & \textbf{0.5} & \textbf{0.7} & \textbf{Mean}\\
\midrule
PROVE & \textbf{36.27} & 24.14 & \textbf{10.15} & \textbf{23.52}\\
w/o Correspondence Matrix & 35.65 & \textbf{24.46} & 7.73 & 22.61\\
Joint Verifier & 36.13 & 23.55 & 8.72 & 22.80\\
\bottomrule
\end{tabular}
\caption{Verifier ablation on validation. Entries are error-class AUPRC.}
\label{tab:correctness_only}
\end{table}
With matched backbone, supervision, and training protocol, PROVE gains 0.72 validation mean AUPRC points over the single-predictor Joint Verifier (Table~\ref{tab:correctness_only}). Learned weighting gains 0.91 points over uniform averaging, with the largest gain at tIoU 0.7 (2.42 points) and a slight drop at 0.5. With model parameters fixed, shuffling reference assignments at inference reduces test mean AUPRC from 21.01 to 19.36.

\begin{table}[!htbp]\small
  \centering
  \setlength{\tabcolsep}{8pt}
  \begin{tabular}{lcccc}
  \toprule
  \textbf{Variant} & \textbf{0.3} & \textbf{0.5} & \textbf{0.7} & \textbf{Mean}\\
  \midrule
  PROVE & \textbf{36.27} & \textbf{24.14} & \textbf{10.15} & \textbf{23.52}\\
  w/o Null Reference & 35.96 & 23.15 & 8.98 & 22.70\\
  w/o Order Prior & 35.41 & 23.03 & 8.86 & 22.43\\
  Hard Argmax & 13.00 & 9.69 & 3.13 & 8.61\\
  \bottomrule
  \end{tabular}
  \caption{Order-aware null-reference aggregation on validation.}
  \label{tab:aggregation_ablation}
  \end{table}
\paragraph{Order-Aware Null-Reference Aggregation.}
Table~\ref{tab:aggregation_ablation} tests reference rejection, the normalized-rank bias, and soft versus hard aggregation. Removing the order prior causes the larger mean reduction and hurts most at strict tIoU, suggesting that procedural rank helps disambiguate temporally close step proposals. Removing null also reduces mean AUPRC by forcing unsupported ego queries to compete only with unrelated references. Hard Argmax uses a straight-through estimator: the forward pass selects the null-aware one-hot argmax, while the backward pass follows the complete soft row so that correspondence and null logits remain trainable.

\paragraph{Correspondence Mechanism.}
For a controlled comparison, all rules in Table~\ref{tab:correspondence_ablation} use the same frozen PROVE checkpoint and pairwise logits, differing only in inference-time assignment. Table~\ref{tab:aggregation_ablation} ablates the proposed row-wise mechanism, while Table~\ref{tab:correspondence_ablation} compares it with globally monotonic alternatives. Ordered dynamic programming enforces a hard monotonic path, whereas the monotonic CRF~\cite{sutton2012introduction} marginalizes over such paths. On this validation split, flexible row-wise assignment performs better when steps may be missing or locally reordered.
\begin{table}[!htbp]\small
\centering
\setlength{\tabcolsep}{8pt}
\begin{tabular}{lcccc}
\toprule
\textbf{Assignment} & \textbf{0.3} & \textbf{0.5} & \textbf{0.7} & \textbf{Mean}\\
\midrule
Soft-row-null & \textbf{36.27} & \textbf{24.14} & \textbf{10.15} & \textbf{23.52}\\
Monotonic CRF & 36.22 & 23.59 & 9.72 & 23.18\\
Ordered DP & 31.72 & 21.25 &  9.45 & 20.8\\
\bottomrule
\end{tabular}
\caption{Correspondence-mechanism ablation on the validation split.}
\label{tab:correspondence_ablation}
\end{table}

\paragraph{Pseudo-correspondence Performance.}
Since EgoMe provides no ground-truth ego--exo correspondences, we construct heuristic pseudo pairs from step semantics, normalized temporal position, and procedural order. These heuristics can favor order-constrained assignments. In Table~\ref{tab:pseudo_correspondence}, the monotonic CRF best fits the pseudo pairs among PROVE variants, while soft-row-null achieves the highest error AP. On a complementary set of caption pairs labeled with DeepSeek and manually checked, PROVE achieves 39.70 Pair F1 versus 37.38 for the explicit metric baseline.
% Supplementary construction details: remove correctness prefixes from step text;
% combine frozen text similarity, normalized temporal-center distance, and
% normalized order distance; apply Hungarian assignment; reject embedding pairs
% below similarity 0.1; treat rejected and unassigned steps as unmatched; and
% review a source-stratified sample. Predicted queries are associated with the
% pseudo-paired segments at tIoU 0.5.

\begin{table}[!htbp]\small
  \centering
  \setlength{\tabcolsep}{2pt}
  \begin{tabular}{lccc}
  \toprule
  \textbf{Variant} & \textbf{Pseudo-Pair F1} & \textbf{Pseudo-Marg. AP} & \textbf{Error AP}\\
  \midrule
  Explicit metric & \textbf{45.96} & \textbf{90.11} & 10.68\\
  Monotonic CRF & 45.23 & 77.80 & 23.18\\
  Ordered DP & 28.41 & 22.27 & 20.80\\
  Soft-row-null & 22.02 & 38.80 & \textbf{23.52}\\
  \bottomrule
  \end{tabular}
  \caption{Pseudo-correspondence consistency and imitation-error AP on validation. Pair F1 evaluates pseudo-pair recovery, and Pseudo-Marg. AP evaluates the full assignment distribution.}
  \label{tab:pseudo_correspondence}
  \end{table}

% Final redesign specification: show three real PROVE cases---high correspondence
% with high correctness, high correspondence with low correctness, and high null.
% For each case, report the ego query, top exo reference, correspondence probability,
% null probability, pairwise correctness, and final error confidence. Mark
% j^\star=\arg\max_j\alpha_{ij} in the heatmap and connect the selected ego/exo
% segments with arrows on their timelines.
\begin{figure*}[!t]
  \centering
  \includegraphics[width=0.95\textwidth]{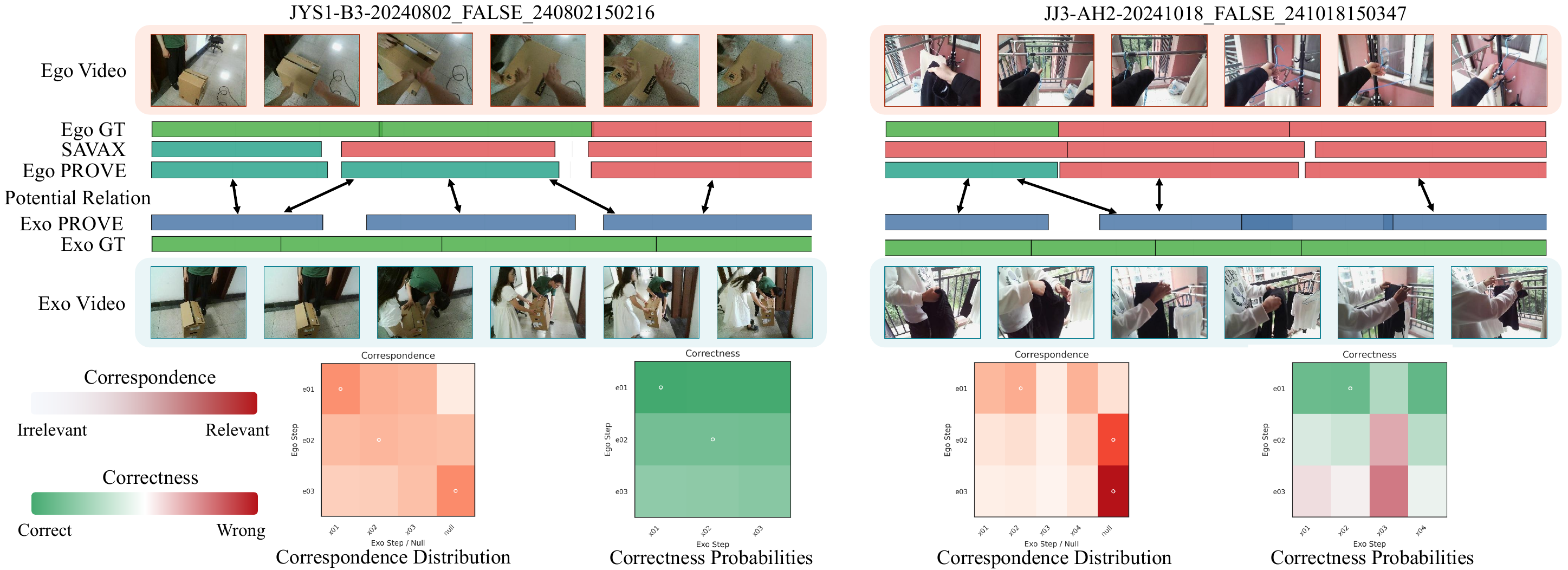}
  \caption{Qualitative visualization of imitation-error cases. Ego/exo timelines show localized steps, while the paired relation matrices expose reference selection and execution correctness.}
  \label{fig:qualitative}
\end{figure*}

\paragraph{Unseen-Procedure Generalization.}
All methods in Table~\ref{tab:generalization} are retrained on the same 4,280 pairs after holding out 19 procedure categories (497 pairs) from training. Evaluation uses 1,906 seen pairs and 719 unseen pairs, comprising the 497 held-out pairs and 222 official-test pairs from unseen categories.

\begin{table}[!htbp]\small
\centering
\setlength{\tabcolsep}{14pt}
\begin{tabular}{lcc}
\toprule
\textbf{Method} & \textbf{Seen AP} & \textbf{Unseen AP}\\
\midrule
SAVA-X & 17.75 & 24.55 \\
Explicit metric & 8.32 & 10.04 \\
PROVE & \textbf{19.88} & \textbf{25.35} \\
\bottomrule
\end{tabular}
\caption{Seen- and unseen-procedure generalization. AP denotes mean error-class AUPRC over tIoU thresholds $\{0.3,0.5,0.7\}$.}
\label{tab:generalization}
\end{table}

PROVE achieves higher absolute AP than SAVA-X on both seen and unseen procedures, showing that reference-conditioned verification remains effective when the procedure category is absent from training.

\subsection{Qualitative Analysis}

Figure~\ref{fig:qualitative} visualizes potential ego--exo relations alongside pairwise correspondence and correctness. In the left case, the third ego query assigns most mass to null while its non-null pairs remain correct; in the right case, the final two queries favor null and receive low correctness for the third exo candidate. The two matrices thus distinguish missing reference support from execution-quality evidence.

\begin{figure}[!t]
  \centering
  \includegraphics[width=\linewidth]{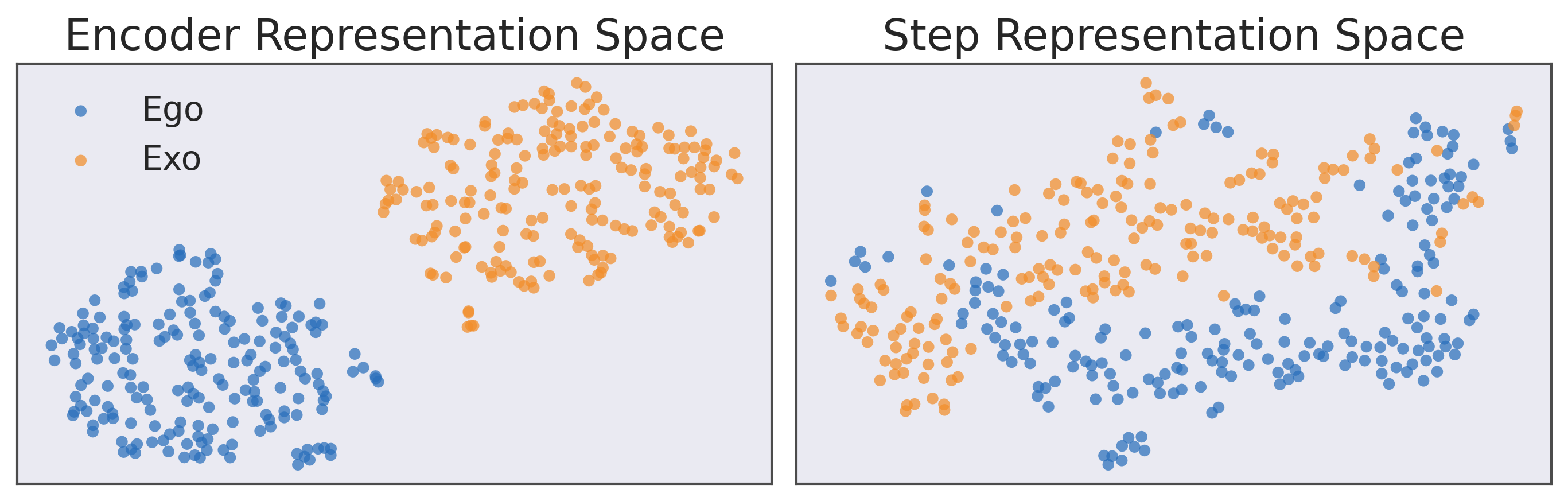}\\
  {\footnotesize (a) Video-level t-SNE}
  \includegraphics[width=\linewidth]{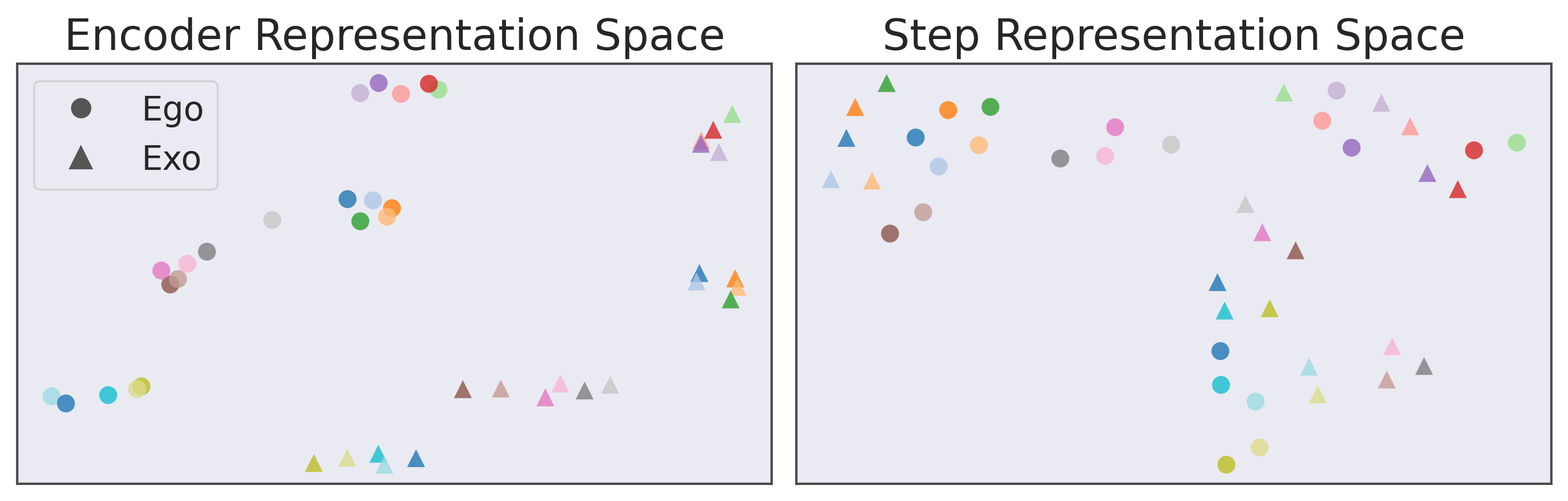}\\
  {\footnotesize (b) Step-level t-SNE}
  \caption{t-SNE visualization of the learned video- and step-level representations. (a) Video descriptors are colored by view. (b) Only steps from correct imitation video pairs are visualized, and their ego/exo matches are reliable. The same color denotes a matched step, with circles for Ego and triangles for Exo.}
  \label{fig:representation_tsne}
\end{figure}
We apply t-SNE to the learned video and step descriptors in Figure~\ref{fig:representation_tsne}. The video-level view in (a) shows that the encoder space ($\mathbf F_L^u$) retains distinct Ego and Exo evidence, whereas shared decoding makes the two views more compatible. The step-level view in (b) preserves local step distinctions in the shared step representation space ($\mathbf z_i^{u}$), suggesting that view discrepancy is reduced without erasing procedural semantics.

\paragraph{Efficiency.}
PROVE’s asymmetric exo-to-ego injection keeps the exo branch independent of the current execution, allowing exo encoding and query decoding to be cached when multiple learners are evaluated against the same demonstration. In contrast, SAVA-X performs early bidirectional cross-view fusion, so its exo representation remains coupled to each ego input and cannot be reused independently. Although PROVE requires 1.04× the parameters and 1.69× the cold-inference GFLOPs of SAVA-X, caching the reusable exo branch reduces PROVE’s per-execution computation by \textbf{42.6\%} relative to its cold inference, resulting in \textbf{0.97×} the online GFLOPs of SAVA-X.

\FloatBarrier

\section{Conclusion}

PROVE formulates ego-to-exo imitation error detection as reference-conditioned verification. Its Parse--Relate--Verify architecture returns localized step queries, correspondence distributions, pairwise correctness scores, and null-reference mass. These outputs expose which reference steps support a decision and where that support is uncertain. On EgoMe, PROVE improves error AUPRC over SAVA-X while preserving temporal localization, and cached exo representations support repeated assessment against the same demonstration. The interfaces between stages allow step parsers and procedural priors to be updated independently. Future work could calibrate null scores to flag unsupported steps and develop targeted feedback for omissions, repetitions, and local reordering.

\section*{Acknowledgments}
\begin{samepage}
This work was supported by the National Natural Science Foundation of China under Grants~U23A20286 and 62301121 and by the Sichuan Science and Technology Program under Grant~2026NSFSC1478.\par
\end{samepage}

\bibliography{sample-base}

\end{document}